%% file: main.tex
\documentclass[10pt,twocolumn,letterpaper]{article}

\usepackage[pagenumbers]{cvpr}

\usepackage{makecell}
\usepackage{algorithm}
\usepackage{algpseudocode}
\usepackage{multirow}
\usepackage{paralist}
\usepackage{adjustbox}
\usepackage{bbding}
\usepackage{xcolor}

\providecommand{\iflatexml}{\iffalse}

\definecolor{corresponding}{HTML}{C779B9}

\iflatexml
    \newcommand{\corremail}{\textcolor{corresponding}{✉}}
    \newcommand{\projecticon}{\textcolor{corresponding}{⌂}}
\else
    \usepackage{fontawesome5}
    \newcommand{\corremail}{\textcolor{corresponding}{\faEnvelope}}
    \newcommand{\projecticon}{\textcolor{corresponding}{\faHome}}
\fi


\definecolor{cvprblue}{rgb}{0.21,0.49,0.74}
\usepackage[pagebackref,breaklinks,colorlinks,allcolors=cvprblue]{hyperref}

\def\confName{CVPR}
\def\confYear{2027}

\title{Behavior-Aligned Embodied Visual Restoration for Vision-Language-Action Models in Smoke-Obscured Environments}

\iflatexml

\author{
    Qianfeng Yang\\
    Nanjing University of Science and Technology
    \and
    Xiang Chen\\
    Nanjing University of Science and Technology
    \and
    Jinhui Tang\\
    Nanjing Forestry University
    \and
    Shuqiang Jiang\\
    University of the Chinese Academy of Sciences
    \and
    Jinshan Pan\\
    Nanjing University of Science and Technology
    \and
    Jiangxin Dong\ \corremail\\
    Nanjing University of Science and Technology\\
    Corresponding author.
}

\else

\author{
    Qianfeng Yang$^{1}$ \quad
    Xiang Chen$^{1}$ \quad
    Jinhui Tang$^{2}$ \quad
    Shuqiang Jiang$^{3}$ \quad
    Jinshan Pan$^{1}$ \quad
    Jiangxin Dong$^{1}$\thanks{Corresponding author.}\\
    $^{1}$Nanjing University of Science and Technology\\
    $^{2}$Nanjing Forestry University\\
    $^{3}$University of the Chinese Academy of Sciences\\
    {\small\projecticon\enspace
    \url{https://github.com/QianfengY/SmokeVLA}}
}

\fi

\begin{document}

\iflatexml

    \maketitle

    \begin{center}
        \projecticon\enspace
        \url{https://github.com/QianfengY/SmokeVLA}
    \end{center}

\else

    \makeatletter
    \let\originalfnsymbol\@fnsymbol
    \renewcommand{\@fnsymbol}[1]{%
        \ifnum#1=1
            \corremail
        \else
            \originalfnsymbol{#1}%
        \fi
    }
    \makeatother

    \maketitle

    \makeatletter
    \let\@fnsymbol\originalfnsymbol
    \makeatother

\fi

\begin{abstract}
Dynamic smoke obscures action-relevant visual cues and can disrupt the closed-loop execution of vision-language-action (VLA) policies. Although visual restoration improves visibility, image fidelity alone does not determine whether restored observations support successful robotic manipulation. 
We propose SmokeVLA, a behavior-aligned embodied visual restoration framework that combines observation-dependent policy feedback with clean-reference supervision. 
Starting from an initial restoration, policy-driven evidence restoration measures the VLA’s directional sensitivity to restoration-induced image changes and spatially attributes the resulting representation response. 
These signals condition a lightweight refinement branch. 
During training, discrepancy-aware representation learning derives global discrepancy and spatial attribution targets from the initial restoration and its clean reference, supervising shared refinement features through auxiliary prediction tasks. 
An action-consistency objective separately supervises the policy outputs induced by refined observations. 
We also build SmokeVLABench, comprising 80K paired clean and smoke-obscured observations with associated robot states, actions, and instructions. 
Experiments with six frozen VLA policies across 12 simulated manipulation tasks show improved task success over the evaluated visual restoration baselines.

\end{abstract}

\vspace{-3mm}
\section{Introduction}
\label{sec:intro}
Vision-language-action (VLA) models connect visual observations and instructions to robot actions, providing a unified framework for robotic manipulation ~\cite{brohan2023rt,kim2024openvla}. Their decisions depend on the visual evidence available at each control step. In smoke-obscured environments, such as those encountered in indoor fire rescue, visibility varies across space and time while the information required for the next action changes as manipulation progresses. A local perception error can alter subsequent actions and observations, making visual robustness crucial in closed-loop execution.

\begin{figure}[!t]
	\centering
	\includegraphics[width=1.0\columnwidth]{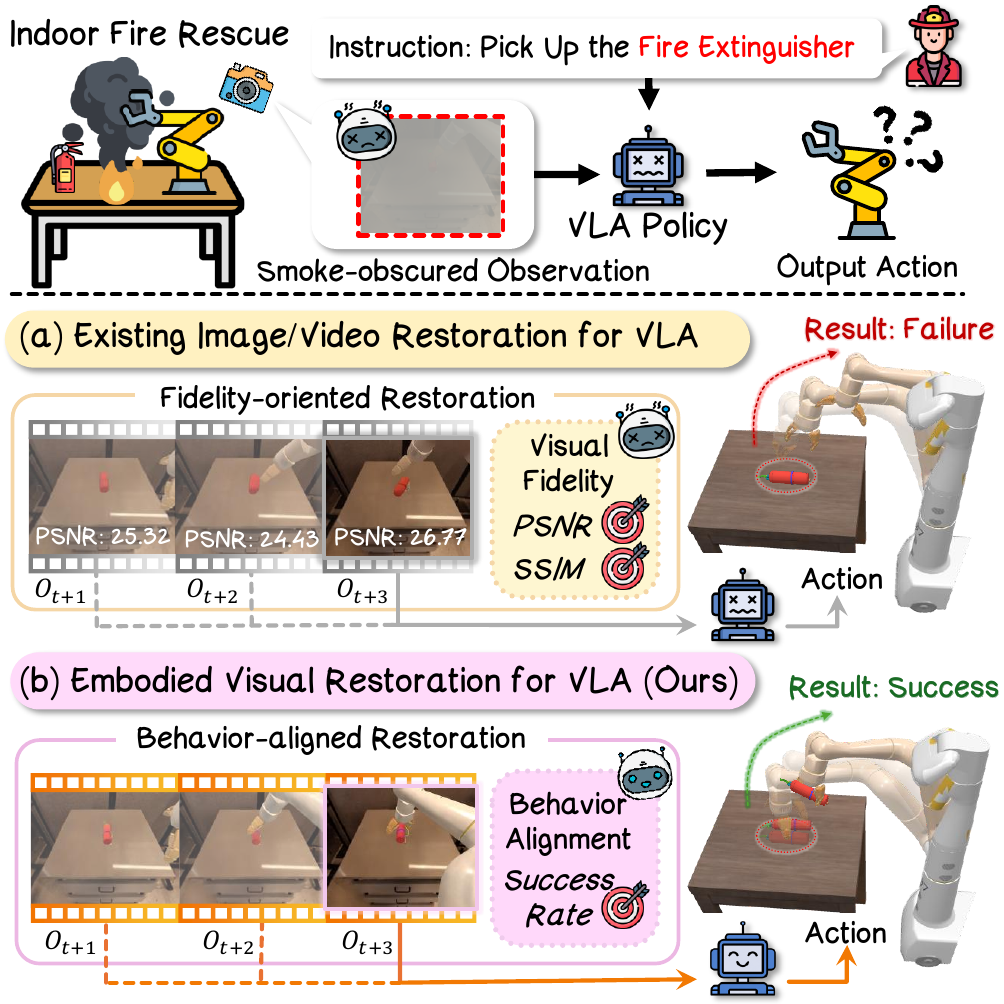}
	\vspace{-6mm}
	\caption{Comparison of existing visual restoration approachs and the proposed \textbf{SmokeVLA} for smoke-obscured robotic manipulation. (a) Existing image/video restoration for VLA~\cite{orjuela2026improving}; (b) our behavior-aligned embodied visual restoration for VLA. Unlike existing methods, SmokeVLA recovers task-relevant visual evidence to promote behavior alignment with clean observations throughout closed-loop task execution, enabling reliable robotic manipulation.}
	\label{proportion}
	\vspace{-4mm}
\end{figure}

A straightforward solution is to restore degraded observations before passing them to a pretrained VLA policy. Image and video dehazing methods \cite{wang2025learning,fan2024driving} can improve visual quality, but fidelity-oriented objectives do not directly constrain the actions induced by their outputs, as illustrated in \cref{proportion}(a). Small corrections near target boundaries or gripper-object contact regions may influence a VLA policy more than extensive changes elsewhere~\cite{shi2026vla}. Task-oriented restoration has already highlighted the importance of downstream utility \cite{chen2025unirestore, yang2023visual}. For embodied manipulation, this motivates us to use VLA policy feedback to guide local visual corrections as observations and task requirements evolve.

Recent studies have begun to adapt visual processing to VLA manipulation. CRT \cite{orjuela2026improving} restores corrupted robot observations using reconstruction and adversarial objectives, while RawVLA \cite{liu2026rawvla} learns a structured image signal processor through the action objective of a frozen VLA policy. These methods establish the value of improving the visual interface to a policy. Action supervision conveys task information via training gradients.
Beyond this, we investigate a complementary mechanism: providing the restoration network with explicit, observation-dependent signals describing how the policy responds to its current restoration. Such signals can condition local refinement at each control step,
alongside supervision that specifies the reference behavior the restored observation should support (see \cref{proportion}(b)).

We introduce SmokeVLA, a behavior-aligned embodied visual restoration framework for VLA models in smoke-obscured environments. 
SmokeVLA leverages observation-dependent policy feedback and clean-reference supervision to guide restoration.
Starting from an initial restoration observation, policy-driven evidence restoration (PD-ER) measures the frozen VLA's directional sensitivity to restoration-induced visual changes and attributes the resulting representation response to image regions. 
These signals condition a refinement branch, allowing its corrections to depend on the current observation, robot state, and task instruction.
However, a strong VLA policy response does not by itself imply a beneficial correction: restoration artifacts or task-irrelevant visual changes can also affect the policy. This motivates an additional reference to guide refinement.

To provide this reference, discrepancy-aware representation learning (DARL) uses paired clean observations to construct supervision in the frozen VLA's decision-related representation space. Specifically, we measure the discrepancy between the initial restoration and its clean reference and attribute that discrepancy to image regions. Auxiliary prediction objectives use these signals to supervise the features shared with the refinement branch. 
Together with action-consistency and residual-preservation objectives, this supervision encourages refinement toward behavior supported by clean observations while discouraging unnecessary image changes.
Both the restoration backbone and VLA policy remain frozen, while only the refinement branch is optimized during training.
At inference, SmokeVLA computes policy feedback signals from the current observation and its initial restoration, without access to clean references.

Supporting this learning and evaluation requires observations that preserve the correspondence among visual inputs, robot states, and actions under changing smoke conditions. 
Therefore, we
construct SmokeVLABench, which provides 80K state-aligned clean/smoke observation pairs with corresponding robot states, actions, and task instructions.
Built on SimplerEnv~\cite{li2024evaluating} and VLABench~\cite{zhang2025vlabench}, it introduces dynamic volumetric smoke with spatial variations and temporal fluctuations in density.
The paired observations support clean-reference supervision, while closed-loop rollouts evaluate how 
smoke and restoration
affect subsequent actions and task outcomes. 
Extensive experiments show the effectiveness of SmokeVLA on diverse manipulation tasks.

We summarize our main contributions as follows:

\begin{compactitem}

\item We introduce \textbf{SmokeVLA}, a behavior-aligned embodied visual restoration framework that uses observation-dependent policy feedback and clean-reference supervision for task-relevant  visual evidence recovery.

\item 
We construct \textbf{SmokeVLABench}, a benchmark providing state-aligned clean/smoke pairs via  action replay and dynamic volumetric smoke, enabling clean-reference supervision and closed-loop evaluation.

\item We show the effectiveness of SmokeVLA through closed-loop evaluations across a range of VLA policies and manipulation tasks, achieving favorable success rates compared with existing restoration methods.

\end{compactitem}

\begin{figure*}[t]
	\centering
	\includegraphics[width=1.0\textwidth]{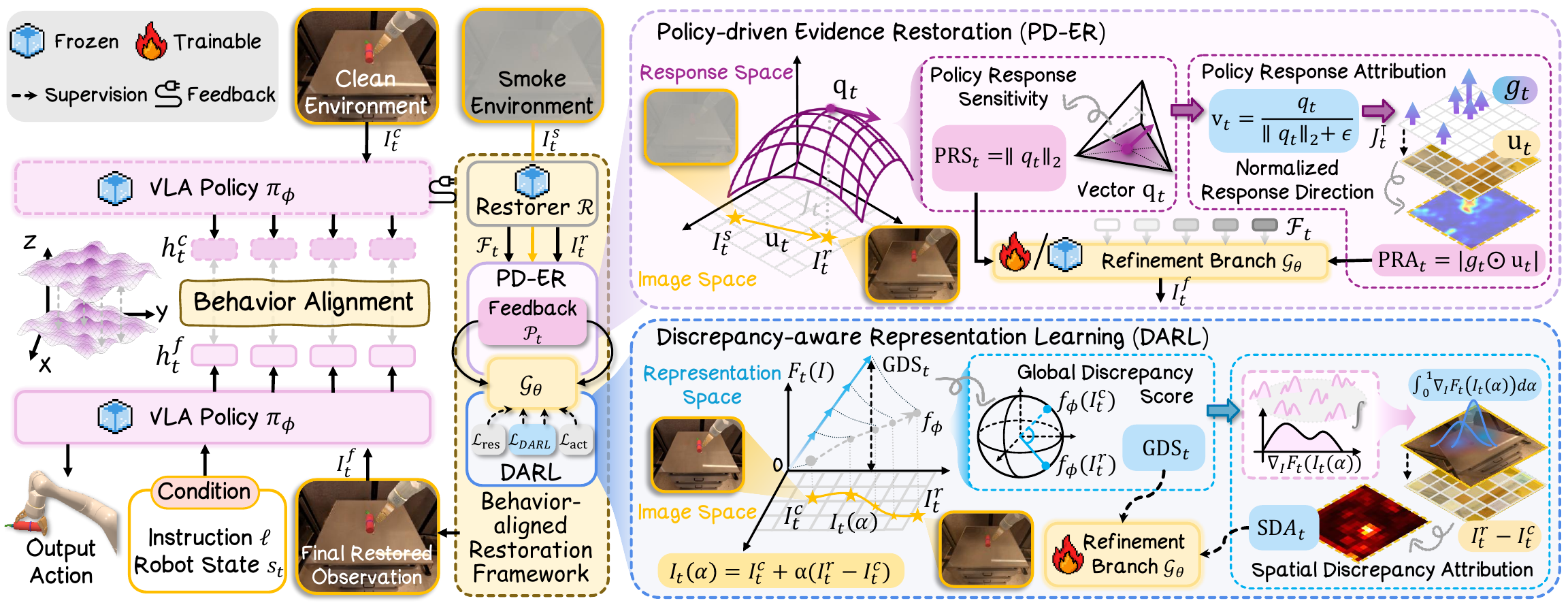}
	\vspace{-6mm}
	\caption{Overall framework of \textbf{SmokeVLA}. Policy-driven evidence restoration measures directional sensitivity to restoration-induced changes via policy response sensitivity and identifies contributing image regions via policy response attribution, guiding task-relevant evidence recovery. Discrepancy-aware representation learning quantifies clean-reference representation discrepancies via global discrepancy score and identifies spatial contributions via spatial discrepancy attribution, supervising refinement features to promote behavior alignment.}
	\label{fig:pipeline}
	\vspace{-3mm}
\end{figure*}

\section{Related Work}
\label{sec:related}

{\flushleft\textbf{Visual restoration}.}
Image restoration aims to recover degraded visual content by improving fidelity to clean references~\cite{li2022all, wang2022uformer, li2025mair, huang2026haze, yang2026unirain}.
Wang et al.~\cite{wang2025learning} design DiffDehaze with fidelity-preserving sampling to improve restoration fidelity in outdoor image dehazing. 
Beyond single image restoration, Fan et al.~\cite{fan2024driving} propose DVD to exploit temporal correspondence through flow-guided sampling and attention fusion for video dehazing.
Despite these advances, visual quality metrics~\cite{huynh2008scope, wang2004image, guan2025weatherbench} remain central to evaluating image and video restoration in non-embodied settings.

In embodied manipulation, visual observations guide action decisions and subsequent interactions in closed-loop execution~\cite{liu2025embodied,sun2024comprehensive,wang2025robot}.
Dynamic smoke in indoor fire rescue environments~\cite{jin2025smokebench} can obscure the visual evidence required for these decisions, disrupting robotic manipulation.
Such disruptions highlight the need for restoration that considers downstream action decisions rather than visual fidelity alone.
In this work, we investigate behavior-aligned visual restoration under smoke occlusion to recover task-relevant visual evidence for reliable robotic manipulation.

\vspace{-3mm}

{\flushleft\textbf{Vision-language-action (VLA)}.}
To support diverse robotic manipulation tasks, vision-language-action (VLA) policies predict robot actions from visual observations and task instructions~\cite{ma2026survey, kawaharazuka2025vision}. 
Representative approaches include RT-2~\cite{brohan2023rt}, OpenVLA~\cite{kim2024openvla}, and $\pi_0$~\cite{black2024pi_0}, spanning different architectures and action-generation paradigms.
Despite these advances, degraded visual observations can still compromise action decisions and reliable closed-loop execution~\cite{fei2026libero}.

Recent studies have explored visual processing to improve VLA robustness under degraded observations~\cite{kim2026learned, liu2025eva, li2026libero}. 
Specifically, Guarnizo Orjuela et al.~\cite{orjuela2026improving} design CRT to restore corrupted observations using reconstruction and adversarial objectives.
Liu et al.~\cite{liu2026rawvla} develop RawVLA to optimize a neural image signal processor via the action objective of a frozen VLA policy.
These approaches demonstrate the value of adapting visual processing to downstream manipulation requirements.
Instead, we propose to leverage observation-dependent policy feedback and clean-reference supervision to recover task-relevant visual evidence.

\noindent\textbf{Robotic manipulation benchmarks.}
Policy performance is commonly evaluated through closed-loop interactions, with task success measuring manipulation outcomes~\cite{mees2022calvin,liu2023libero, li2025embodied}.
Li et al.~\cite{li2024evaluating} propose SimplerEnv for standardized real-to-sim evaluation of robotic manipulation policies. Zhang et al.~\cite{zhang2025vlabench} introduce VLABench for evaluating diverse tasks requiring fine-grained manipulation.
Building on these, we construct SmokeVLABench to support clean-reference supervision and evaluate the effects of visual restoration on closed-loop manipulation across diverse tasks under dynamic smoke occlusion.

\vspace{-2mm}
\section{Proposed Method}
\label{sec:method}
SmokeVLA combines observation-dependent policy feedback with clean-reference supervision.
A frozen restoration backbone first produces an initial restoration and visual features. 
Policy-driven evidence restoration computes directional sensitivity and spatial attribution signals using the frozen VLA to condition a refinement branch.
During training, discrepancy-aware representation learning supervises shared refinement features through auxiliary prediction of global discrepancy and spatial attribution targets.
Action-consistency and residual-preservation objectives constrain the final restoration to preserve clean-reference policy behavior while avoiding unnecessary visual changes.

\vspace{-1mm}
\subsection{Problem formulation and framework}
\label{sec:overall}
At control step $t$, the available inputs are a smoke-obscured observation $I_t^s$, robot state $\mathbf{s}_t$, and task instruction $\ell$. 
We seek a restored observation $I_t^f$ that brings the VLA's decision-related representation closer to that of the clean reference $I_t^c$, supporting consistent behavior.
Paired clean observations provide reference supervision during training and are not required by the restoration model at inference. Each training pair is assumed to depict the same underlying scene state.
Let $\pi_\phi$ denote the frozen VLA policy with parameters $\phi$. 
We extract an intermediate decision-related representation $\mathbf{h}_t$ encoding visual and task cues~\cite{dong2026does}:
\begin{equation}
\mathbf{h}_t = f_\phi(I_t,\mathbf{s}_t,\ell),
\label{eq:vla_representation}
\end{equation}
where $f_\phi(\cdot,\cdot,\cdot)$ is the feature extraction function within $\pi_\phi$.
For all response and discrepancy measurements, we fix $\mathbf{s}_t$ and $\ell$, and write $f_\phi(I_t)=f_\phi(I_t,\mathbf{s}_t,\ell)$.
We treat these representations as proxies for policy behavior and supervise the final policy output separately. 
As shown in \cref{fig:pipeline}, a frozen Restorer $\mathcal R$ yields an initial restoration $I_t^r$ and features $\mathcal F_t$:
\begin{equation}
(I_t^r,\mathcal F_t)=\mathcal R(I_t^s).
\label{eq:init_restore}
\end{equation}

SmokeVLA augments $\mathcal{R}$ with policy-driven evidence restoration (PD-ER), which constructs 
policy feedback
$\mathcal{P}_t$ by combining the directional sensitivity and spatial attribution of the frozen VLA's decision representation.
A learnable refinement branch $\mathcal{G}_\theta$ integrates $\mathcal{P}_t$ with the restorer features $\mathcal{F}_t$ via a lightweight Transformer~\cite{vaswani2017attention}, followed by a decoder to predict visual corrections.
The final restored observation $I_t^f$ for VLA action prediction is given by
\begin{equation}
I_t^f = I_t^r +
\mathcal{G}_\theta(\mathcal{F}_t,\mathcal{P}_t).
\label{eq:refinement}
\end{equation}

During training, discrepancy-aware representation learning (DARL) constructs global and spatial supervision targets from the decision-related representation discrepancy between $I_t^r$ and $I_t^c$.
Two auxiliary heads predict these targets from the Transformer features shared with the residual decoder, yielding $\mathcal{L}_{\mathrm{DARL}}$.
Moreover, an action-consistency loss $\mathcal{L}_{\mathrm{act}}$~\cite{kim2026learned} aligns the VLA outputs from $I_t^f$ and $I_t^c$, while a residual-preservation loss $\mathcal{L}_{\mathrm{res}}$~\cite{zhu2017unpaired} penalizes unnecessary corrections.
The overall training objective $\mathcal{L}_{\mathrm{total}}$ is given by
\begin{equation}
\mathcal{L}_{\mathrm{total}}
=
\lambda_{\mathrm{DARL}}\mathcal{L}_{\mathrm{DARL}}
+
\lambda_{\mathrm{act}}\mathcal{L}_{\mathrm{act}}
+
\lambda_{\mathrm{res}}\mathcal{L}_{\mathrm{res}},
\label{eq:total_loss}
\end{equation}
where $\lambda_{\mathrm{DARL}}$, $\lambda_{\mathrm{act}}$, and $\lambda_{\mathrm{res}}$ denote the objective weights.

\vspace{-1mm}
\subsection{Policy-driven evidence restoration}
\label{sec:policy_restoration}
At each execution step, we quantify the VLA's sensitivity to the restoration direction and spatially attribute its response, yielding policy response sensitivity $\mathrm{PRS}_t$ and policy response attribution $\mathrm{PRA}_t$ as feedback to guide refinement.

\noindent\textbf{Policy response sensitivity.}
We first define the direction of the image change introduced by the initial restoration:
\begin{equation}
\mathbf{u}_t =
\frac{I_t^r-I_t^s}
{\|I_t^r-I_t^s\|_2+\epsilon},
\label{eq:restoration_direction}
\end{equation}
where $\|\cdot\|_2$ denotes the $L_2$ norm over all image elements, and $\epsilon>0$ ensures numerical stability.
This controls the overall change magnitude when measuring the representation response. Let $J_t=\partial f_\phi(I)/\partial I|_{I=I_t^r}$~\cite{baydin2018automatic}. We compute
\begin{equation}
\mathbf{q}_t = J_t\mathbf{u}_t,
\qquad
\mathrm{PRS}_t=\|\mathbf{q}_t\|_2.
\label{eq:prs}
\end{equation}

The Jacobian-vector product $\mathbf{q}_t$ describes the local representation response of $f_\phi$ at $I_t^r$ along the restoration direction. $\mathrm{PRS}_t$ therefore measures directional sensitivity of the selected representation.
A larger $\mathrm{PRS}_t$ indicates greater local representation sensitivity along the restoration direction.

\noindent\textbf{Policy response attribution.}
To identify spatial contributions to this local response, we normalize its direction and compute a vector-Jacobian product:
\begin{equation}
\mathbf{v}_t=
\frac{\mathbf{q}_t}
{\|\mathbf{q}_t\|_2+\epsilon},\quad
\mathbf{g}_t=
J_t^\top
\mathbf{v}_t,
\label{eq:response_direction}
\end{equation}
where $\top$ is transpose.
The vector-Jacobian product $\mathbf{g}_t$ maps the representation response direction $\mathbf{v}_t$ to image space sensitivity.
Following gradient-based attribution~\cite{ancona2017towards}, we define
\begin{equation}
\mathrm{PRA}_t=
\left|
\mathbf{g}_t\odot\mathbf{u}_t
\right|,
\label{eq:pra}
\end{equation}
where $\odot$ denotes element-wise multiplication and $|\cdot|$ denotes the element-wise absolute value.
$\mathrm{PRA}_t$ measures the magnitude of each coordinate’s contribution along the current restoration direction. Its interpretation is tied to the changes already introduced by Restorer $\mathcal R$, and locations left unchanged have zero directional attribution. 

\noindent\textbf{Response-conditioned refinement.}
We construct policy feedback $\mathcal{P}_t=\{\mathrm{PRS}_t,\mathrm{PRA}_t\}$ to condition visual refinement.
Specifically, the multi-scale restoration features $\mathcal{F}_t$ are projected into visual tokens $\mathbf{Z}_t^v$, while the response attribution $\mathrm{PRA}_t$ and response sensitivity $\mathrm{PRS}_t$ are encoded into aligned attribution tokens $\mathbf{Z}_t^a$ and a sensitivity embedding $\mathbf{e}_t^s$, respectively.
These representations are fused through element-wise addition:
\begin{equation}
\mathbf{Z}_t =
\mathbf{Z}_t^v +
\mathbf{Z}_t^a +
\operatorname{Broadcast}(\mathbf{e}_t^s),
\label{eq:evidence_fusion}
\end{equation}
where $\operatorname{Broadcast}(\cdot)$ broadcasts $\mathbf{e}_t^s$ along the token dimension of $\mathbf{Z}_t^v$.
The fused tokens $\mathbf{Z}_t$ are then processed by a lightweight Transformer~\cite{vaswani2017attention}, whose features support residual decoding and DARL supervision.

\vspace{-1mm}
\subsection{Discrepancy-aware representation learning}
\label{sec:darl}
Paired clean observations provide a reference for measuring representation discrepancies left by the initial restoration.
DARL uses their global
discrepancy score $\mathrm{GDS}_t$
and spatial discrepancy attribution $\mathrm{SDA}_t$ to supervise the refinement.

\noindent\textbf{Global discrepancy score.}
We measure the discrepancy between $I_t^r$ and $I_t^c$ in the frozen VLA representation space:
\begin{equation}
\mathrm{GDS}_t
=
1-
\operatorname{cos}
\big(f_\phi(I_t^r),f_\phi(I_t^c)\big),
\label{eq:gds}
\end{equation}
where $\operatorname{cos}(\cdot,\cdot)$ denotes cosine similarity.
Larger $\mathrm{GDS}_t$ indicates greater discrepancy between the two representations.

\noindent\textbf{Spatial discrepancy attribution.}
While $\mathrm{GDS}_t$ measures the global representation discrepancy, it does not reveal the contributions of individual image locations.
To characterize these contributions, we define
$F_t(I)=1-\operatorname{cos}(f_\phi(I),f_\phi(I_t^c))$,
with the clean reference held fixed.
We then consider a linear interpolation path
$I_t(\alpha)=I_t^c+\alpha(I_t^r-I_t^c)$
and compute integrated-gradient attribution~\cite{sundararajan2017axiomatic}:
\begin{equation}
\mathrm{SDA}_t=
(I_t^r-I_t^c)\odot
\int_0^1
\nabla_I F_t(I_t(\alpha))\,d\alpha.
\label{eq:sda}
\end{equation}
where $\nabla_I$ is the gradient and $\alpha$ is the interpolation parameter.
The integrated gradients capture how the discrepancy responds to image changes along the path, while the image difference accounts for the actual change at each location.
Since $F_t(I_t^c)=0$ and $F_t(I_t^r)=\mathrm{GDS}_t$, the signed attributions sum to the global discrepancy under exact integration.

\noindent\textbf{Representation supervision.}
Two auxiliary heads predict the global discrepancy and patch-wise attribution priorities from the shared Transformer features to supervise the refinement branch.
The supervision objective is defined as
\begin{equation}
\begin{aligned}
\mathcal{L}_{\mathrm{DARL}}
=&\;
\operatorname{Smooth\mathcal{L}_1}
\big(
\widehat{\mathrm{GDS}}_t,
\widetilde{\mathrm{GDS}}_t
\big)\\
&+
\lambda_{\mathrm{rank}}
\mathcal{L}_{\mathrm{rank}}
\big(
\hat{\mathbf{p}}_t,
\operatorname{Agg}(\mathrm{SDA}_t)
\big),
\end{aligned}
\label{eq:darl_loss}
\end{equation}
where $\widehat{\mathrm{GDS}}_t$ and $\widetilde{\mathrm{GDS}}_t$ denote the predicted score and standardized target, respectively.
$\hat{\mathbf{p}}_t$ denotes predicted patch-wise priorities, while $\operatorname{Agg}(\cdot)$ aggregates signed attributions into patch-wise contribution magnitudes.
$\operatorname{Smooth\mathcal{L}_1}$~\cite{girshick2015fast} provides robust regression, while $\mathcal{L}_{\mathrm{rank}}$~\cite{burges2005learning} enforces relative ordering, with $\lambda_{\mathrm{rank}}$ balancing the two losses.
These objectives guide the refinement branch to capture both global 
representation
discrepancies and their spatial contributions, promoting the recovery of task-relevant visual evidence.

\begin{figure}[!t]
	\centering
	\includegraphics[width=1.0\columnwidth]{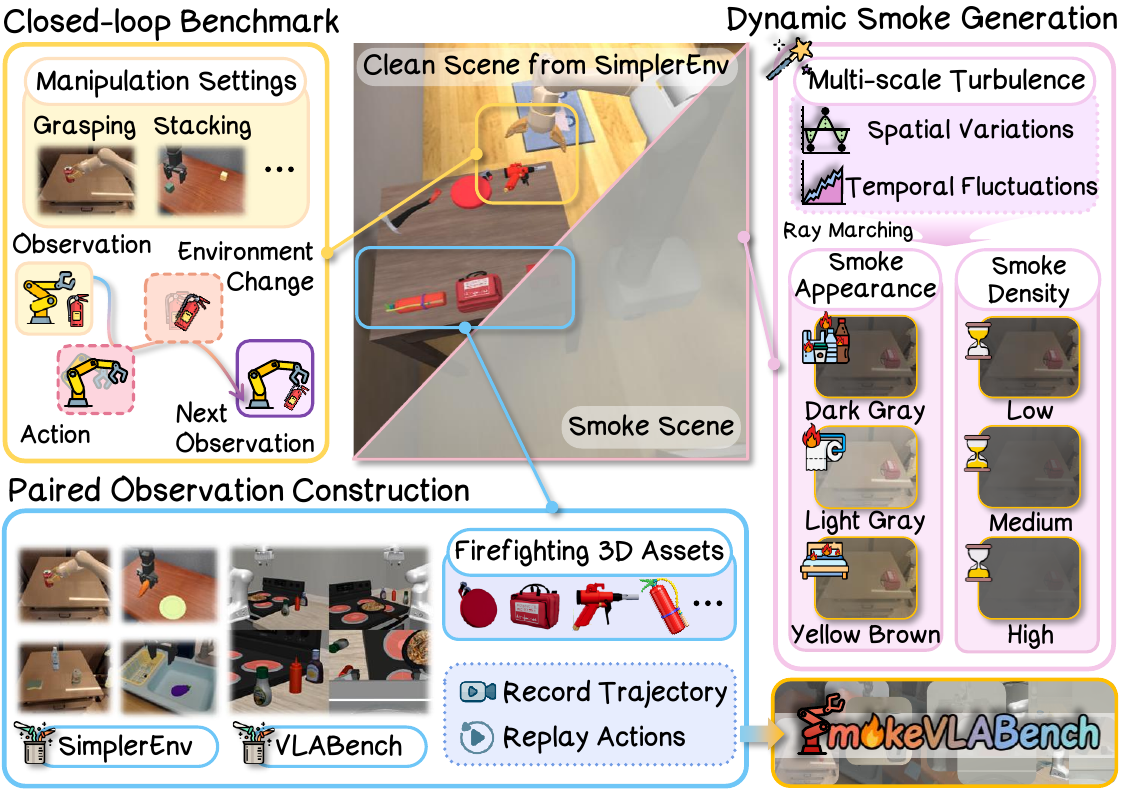}
	\vspace{-6mm}
	\caption{\textbf{SmokeVLABench} integrates dynamic smoke generation, paired observation construction, and closed-loop evaluation.
    }
	\label{fig:smokevlabench}
	\vspace{-4mm}
\end{figure}

\subsection{SmokeVLABench}
\label{sec:smokevlabench}

\noindent\textbf{Dynamic smoke generation.}
As shown in \cref{fig:smokevlabench}, 
we model volumetric smoke with multi-scale turbulence~\cite{perlin1985image} to introduce spatial density variations and temporal fluctuations, and render it using ray marching.
We combine three smoke appearances (dark gray, yellow brown, and light gray) with three density levels (low, medium, and high) to approximate variations across burning materials and stages, yielding nine configurations.
These configurations cover variations in smoke appearance and occlusion severity.

\noindent\textbf{Paired observation construction.}
SmokeVLABench is built on SimplerEnv~\cite{li2024evaluating} and VLABench~\cite{zhang2025vlabench} and contains 80K clean/smoke observation pairs, together with robot states, actions, and instructions. Six 3D assets for fire rescue are additionally incorporated as manipulation targets.
We first record clean trajectories containing RGB images, depth maps, robot states, and actions, then replay the recorded actions from matched initial states under different smoke conditions to obtain state-aligned degraded observations.

\noindent\textbf{Closed-loop benchmark.}
The benchmark contains 12 manipulation tasks, with six from each simulation environment. Clean, smoke-obscured, and restoration-assisted rollouts start from matched initial states, covering different smoke configurations. At each control step, the frozen policy predicts actions from observations generated by the corresponding visual-processing pipeline. Subsequent trajectories may therefore diverge as restoration changes actions and interactions. Paired data provide clean-reference supervision, while closed-loop rollouts assess restoration effects on task outcomes. We report success rate in both environments, with an additional progress score on VLABench.

\begin{table*}[t]
\caption{
Quantitative comparison of restoration methods for VLA on SimplerEnv under smoke occlusion.
Rows list smoke and restoration methods, and columns group VLA policies, tasks, and smoke conditions (DS: dark gray, YS: yellow brown, LS: light gray). Results are SR (\%) computed at each density level and then averaged across three levels. Best and second-best are \textbf{bold} and \underline{underlined}, respectively.
}
\label{tab:simplerenv_smoke_results}
\vspace{-2mm}
\centering
\small
\renewcommand{\arraystretch}{1.18}
\setlength{\tabcolsep}{3.2pt}

\resizebox{\linewidth}{!}{
\begin{tabular}{lc*{18}{c}}
\toprule[1.2pt]

\multirow[c]{3}{*}{\raisebox{-1.8ex}{Method}}
&
\multirow[c]{3}{*}{\raisebox{-1.8ex}{Pub.}}
& \multicolumn{6}{c}{\textbf{RT-1}~\cite{brohan2022rt}}
& \multicolumn{6}{c}{\textbf{Octo}~\cite{team2024octo}}
& \multicolumn{6}{c}{\textbf{CogACT}~\cite{li2024cogact}} \\

\cmidrule(lr){3-8}
\cmidrule(lr){9-14}
\cmidrule(lr){15-20}

&
& \multicolumn{3}{c}{Object Repositioning}
& \multicolumn{3}{c}{Object Picking}
& \multicolumn{3}{c}{Surface Placement}
& \multicolumn{3}{c}{Container Placement}
& \multicolumn{3}{c}{Receptacle Placement}
& \multicolumn{3}{c}{Object Stacking} \\

\cmidrule(lr){3-5}
\cmidrule(lr){6-8}
\cmidrule(lr){9-11}
\cmidrule(lr){12-14}
\cmidrule(lr){15-17}
\cmidrule(lr){18-20}

&
& DS & YS & LS
& DS & YS & LS
& DS & YS & LS
& DS & YS & LS
& DS & YS & LS
& DS & YS & LS \\

\midrule[0.8pt]

Smoke Baseline
& --
& 26.19 & 30.95 & 25.00
& 23.70 & 30.37 & 24.44
& 0.00 & 0.00 & 0.00
& 0.00 & 2.56 & 0.00
& 47.62 & 71.43 & 38.10
& 33.33 & 33.33 & 23.81
\\

Restormer~\cite{zamir2022restormer}
& \textit{CVPR'22}
& \underline{86.90} & 85.71 & 70.24
& \underline{85.19} & 80.74 & 79.26
& \underline{57.58} & 39.39 & 3.03
& 48.72 & 33.33 & 28.21
& 66.67 & \underline{85.71} & \underline{76.19}
& \textbf{90.48} & 57.14 & \underline{47.62}
\\

HazeFlow~\cite{shin2025hazeflow}
& \textit{ICCV'25}
& 60.71 & 60.71 & 41.67
& 53.33 & 60.74 & 57.04
& 6.06 & 6.06 & 0.00
& 2.56 & 0.00 & 12.82
& 71.43 & 66.67 & \underline{76.19}
& 28.57 & 14.29 & 19.05
\\

FoundIR~\cite{li2025foundir}
& \textit{ICCV'25}
& \textbf{88.10} & \textbf{91.67} & 66.67
& \textbf{85.93} & \textbf{88.15} & 72.59
& 51.52 & \underline{45.45} & \underline{15.15}
& 64.10 & \underline{46.15} & 33.33
& \underline{85.71} & 76.19 & 66.67
& 80.95 & \textbf{76.19} & 42.86
\\

DiffDehaze~\cite{wang2025learning}
& \textit{CVPR'25}
& 57.14 & 58.33 & 55.95
& 40.00 & 43.70 & 36.30
& 21.21 & 24.24 & 12.12
& 15.38 & 7.69 & 15.38
& 38.10 & 42.86 & 33.33
& 28.57 & 28.57 & 14.29
\\

CoA~\cite{ma2025coa}
& \textit{CVPR'25}
& 73.81 & 55.95 & 61.90
& 82.96 & 72.59 & 70.37
& \textbf{60.61} & 39.39 & 9.09
& \underline{69.23} & 25.64 & 15.38
& 71.43 & 76.19 & 71.43
& 76.19 & \underline{66.67} & \textbf{57.14}
\\

BiLaLoRA~\cite{zhang2026bilevel}
& \textit{CVPR'26}
& 79.76 & 69.05 & 44.05
& 79.26 & 60.74 & 46.67
& 45.45 & 12.12 & 3.03
& 64.10 & 5.13 & 2.56
& 71.43 & 52.38 & 23.81
& 57.14 & 33.33 & 23.81
\\

FoundIRv2~\cite{chen2026foundir}
& \textit{CVPR'26}
& 58.33 & 63.10 & \underline{78.57}
& 78.52 & 74.81 & \underline{82.22}
& 21.21 & 15.15 & 6.06
& 38.46 & \textbf{64.10} & \underline{43.59}
& 71.43 & 80.95 & \textbf{85.71}
& 61.90 & 61.90 & 42.86
\\

\textbf{Ours}
& \textit{Proposed}
& \textbf{88.10} & \underline{86.90} & \textbf{82.14}
& 84.44 & \underline{86.67} & \textbf{85.19}
& \underline{57.58} & \textbf{54.55} & \textbf{24.24}
& \textbf{89.74} & \textbf{64.10} & \textbf{51.28}
& \textbf{95.24} & \textbf{95.24} & \textbf{85.71}
& \underline{85.71} & \textbf{76.19} & \textbf{57.14}
\\

\bottomrule[1.2pt]
\end{tabular}
}
\vspace{-2mm}
\end{table*}

\begin{figure*}[t]
	\centering
	\includegraphics[width=1.0\textwidth]{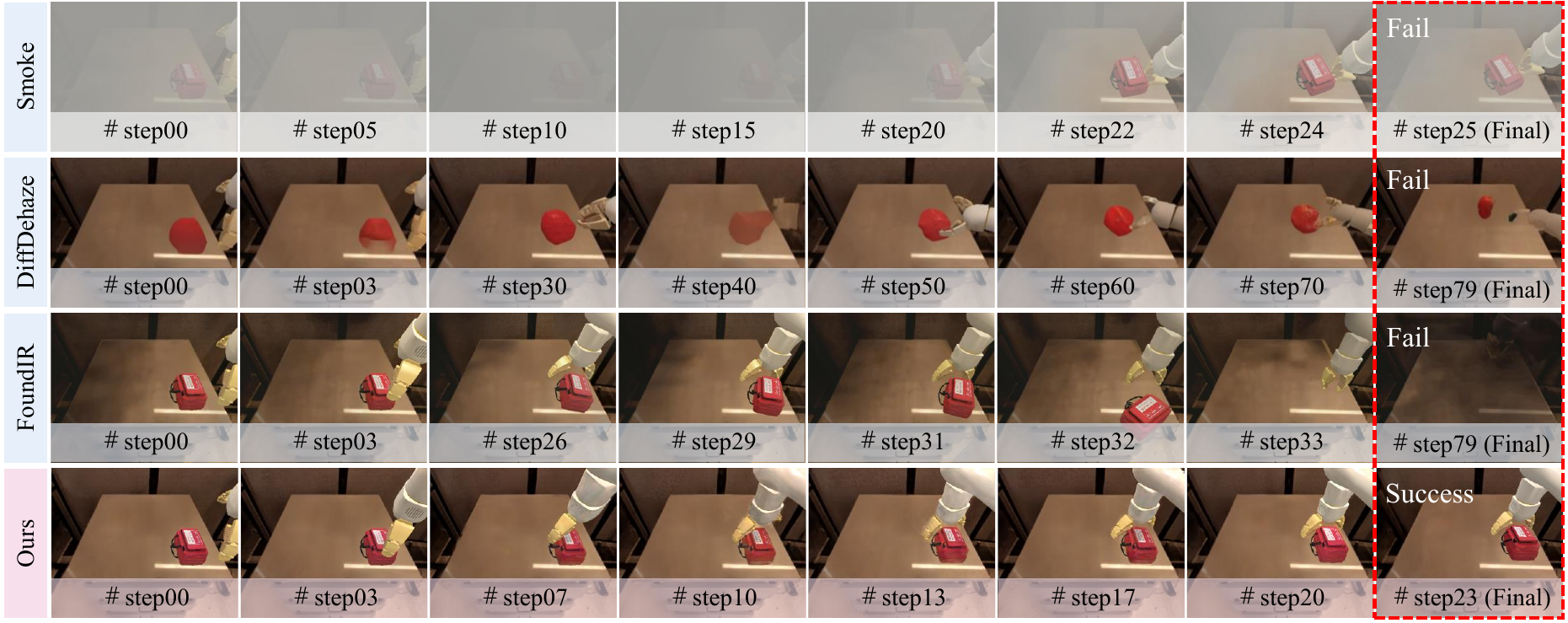}
	\vspace{-6mm}
    \caption{Qualitative comparison of closed-loop trajectories on the object picking task under medium density light gray smoke condition. Selected execution steps and outcomes are shown for Smoke, DiffDehaze, FoundIR, and SmokeVLA, with only SmokeVLA succeeding.
}
	\label{fig:qualitative}
	\vspace{-4mm}
\end{figure*}

\begin{table*}[t]
\caption{
Quantitative comparison of restoration methods for VLA on VLABench under smoke occlusion.
ID, VD, and IR denote single image dehazing, video dehazing, and image restoration methods, respectively. Best and second-best are \textbf{bold} and \underline{underlined}, respectively.
}
\label{tab:vlabench_smoke}
\vspace{-2mm}

\centering
\fontsize{7.2pt}{8.4pt}\selectfont
\renewcommand{\arraystretch}{1.05}
\setlength{\tabcolsep}{2.3pt}

\resizebox{\linewidth}{!}{
\begin{tabular}{lcc*{10}{c}}
\toprule[1.2pt]

\multirow[c]{2}{*}[-0.6ex]{VLA}
& \multirow[c]{2}{*}[-0.6ex]{Tasks}
& \multirow[c]{2}{*}[-0.6ex]{Metrics}
& \multirow[c]{2}{*}[-0.6ex]{\shortstack[c]{Smoke\\Baseline}}
& \multicolumn{4}{c}{\textbf{ID}}
& \multicolumn{1}{c}{\textbf{VD}}
& \multicolumn{3}{c}{\textbf{IR}}
& \multirow[c]{2}{*}[-0.6ex]{\textbf{Ours}}
\\

\cmidrule(lr){5-8}
\cmidrule(lr){9-9}
\cmidrule(lr){10-12}

&
&
&
& DiffDehaze~\cite{wang2025learning}
& HazeFlow~\cite{shin2025hazeflow}
& CoA~\cite{ma2025coa}
& BiLaLoRA~\cite{zhang2026bilevel}
& DVD~\cite{fan2024driving}
& Restormer~\cite{zamir2022restormer}
& FoundIR~\cite{li2025foundir}
& FoundIRv2~\cite{chen2026foundir}
&
\\

\midrule[0.8pt]

\multirow[c]{4}{*}{X-VLA~\cite{zheng2026x}}
& \multirow[c]{2}{*}{\shortstack[c]{Object\\Picking}}
& SR~$\uparrow$
& 54.50
& 78.04
& 65.34
& \underline{90.74}
& 83.07
& 78.57
& 89.95
& \textbf{95.50}
& 60.32
& \underline{90.74}
\\

&
& PS~$\uparrow$
& 58.99
& 81.08
& 69.58
& \underline{94.18}
& 86.24
& 83.60
& 92.72
& \textbf{97.49}
& 64.29
& 93.39
\\

\addlinespace[1.5pt]

&
\multirow[c]{2}{*}{\shortstack[c]{Object\\Retrieval}}
& SR~$\uparrow$
& 21.21
& 42.42
& 37.37
& 40.40
& \underline{45.45}
& 39.39
& \underline{45.45}
& \underline{45.45}
& 35.35
& \textbf{46.46}
\\

&
& PS~$\uparrow$
& 43.94
& 64.65
& 56.57
& 63.13
& 63.64
& 56.57
& \underline{65.15}
& \textbf{70.20}
& 57.07
& 63.64
\\

\midrule[0.5pt]

\multirow[c]{4}{*}{$\pi_{0.5}$~\cite{intelligence2025pi_}}
& \multirow[c]{2}{*}{\shortstack[c]{Object\\Pouring}}
& SR~$\uparrow$
& 22.65
& 55.13
& 43.16
& 54.70
& 52.99
& 45.73
& 59.83
& \underline{60.26}
& 32.91
& \textbf{65.38}
\\

&
& PS~$\uparrow$
& 54.56
& 74.93
& 69.66
& 75.07
& 75.36
& 71.08
& \underline{79.77}
& 79.49
& 63.68
& \textbf{80.06}
\\

\addlinespace[1.5pt]

&
\multirow[c]{2}{*}{\shortstack[c]{Object\\Pulling}}
& SR~$\uparrow$
& 23.08
& 38.46
& 28.21
& 47.01
& 47.01
& 47.01
& \underline{47.86}
& 35.90
& 35.04
& \textbf{54.70}
\\

&
& PS~$\uparrow$
& 35.04
& 54.70
& 45.30
& 63.68
& 61.54
& 60.68
& \underline{66.24}
& 56.84
& 48.72
& \textbf{67.52}
\\

\midrule[0.5pt]

\multirow[c]{4}{*}{$\pi_0$~\cite{black2024pi_0}}
& \multirow[c]{2}{*}{\shortstack[c]{Precision\\Picking}}
& SR~$\uparrow$
& 44.91
& 60.19
& 56.94
& \underline{85.19}
& 71.76
& 78.24
& 84.72
& 84.26
& 61.57
& \textbf{90.28}
\\

&
& PS~$\uparrow$
& 50.23
& 68.75
& 65.05
& 91.67
& 80.56
& 86.57
& \underline{92.36}
& 92.13
& 69.44
& \textbf{94.91}
\\

\addlinespace[1.5pt]

&
\multirow[c]{2}{*}{\shortstack[c]{Object\\Insertion}}
& SR~$\uparrow$
& 14.53
& 43.59
& 32.48
& 49.57
& 50.43
& 50.43
& 49.57
& \underline{52.14}
& 47.01
& \textbf{57.26}
\\

&
& PS~$\uparrow$
& 54.70
& 71.79
& 64.10
& 74.79
& 75.21
& 75.21
& 74.79
& \underline{76.07}
& 73.08
& \textbf{78.63}
\\

\bottomrule[1.2pt]
\end{tabular}
}

\vspace{-4mm}
\end{table*}

\vspace{-2mm}
\section{Experimental Results}
\label{sec:experiments}
\subsection{Experimental settings}

{\flushleft\textbf{Benchmarks}.}~
To evaluate the proposed SmokeVLA across diverse manipulation scenarios and VLA policies, we conduct experiments on SmokeVLABench. 
This benchmark builds upon SimplerEnv~\cite{li2024evaluating} based on SAPIEN~\cite{xiang2020sapien} and VLABench~\cite{zhang2025vlabench} based on MuJoCo~\cite{todorov2012mujoco}.
We adopt six frozen VLA policies, i.e., RT-1~\cite{brohan2022rt}, Octo~\cite{team2024octo}, and CogACT~\cite{li2024cogact} on SimplerEnv, and X-VLA~\cite{zheng2026x}, $\pi_{0.5}$~\cite{intelligence2025pi_}, and $\pi_0$~\cite{black2024pi_0} on VLABench.
Spanning different architectures and training paradigms, these policies enable us to assess the applicability of behavior-aligned restoration across VLA.

\vspace{-3mm}
{\flushleft\textbf{Protocols}.}~
We report success rate (SR) as the percentage of successfully completed episodes and progress score (PS) to measure task progress. To isolate the effects of smoke occlusion and visual restoration from inherent policy failures, we retain only evaluation episodes successfully completed by the frozen VLA under clean observations, yielding a clean SR of 100\%.

\vspace{-3mm}
{\flushleft\textbf{Compared baselines}.}~
We compare SmokeVLA with image dehazing methods (BiLaLoRA~\cite{zhang2026bilevel}, CoA~\cite{ma2025coa}, HazeFlow~\cite{shin2025hazeflow} and DiffDehaze~\cite{wang2025learning}), video dehazing method DVD~\cite{fan2024driving}, and image restoration methods (Restormer~\cite{zamir2022restormer}, FoundIR~\cite{li2025foundir} and FoundIRv2~\cite{chen2026foundir}). 
Restored observations from each method are fed into the same frozen VLA policy under matched evaluation conditions for a fair comparison.

\vspace{-3mm}
{\flushleft\textbf{Implementation details}.}~
We implement SmokeVLA using Restormer~\cite{zamir2022restormer} as the frozen restoration backbone.
For each VLA, we independently train a refinement branch comprising a two-layer Transformer with four attention heads and a residual decoder.
Training uses AdamW~\cite{loshchilov2017decoupled} for 10 epochs with a constant learning rate of $10^{-4}$, a batch size of 8, and an input resolution of $640\times512$.
The loss weights $\lambda_{\mathrm{DARL}}$, $\lambda_{\mathrm{act}}$, $\lambda_{\mathrm{res}}$, and $\lambda_{\mathrm{rank}}$ are set to 0.05, 1, 0.02, and 5, respectively.
All experiments are conducted on a server equipped with 8 NVIDIA
RTX 4090 GPUs.

\subsection{Main results}

{\flushleft\textbf{Results on SimplerEnv}.}~
\Cref{tab:simplerenv_smoke_results} summarizes the success rates of different restoration methods across six manipulation tasks and three VLA policies under varying smoke conditions.
SmokeVLA achieves the best or second-best performance in 17 of 18 comparisons, showing its effectiveness across diverse manipulation tasks and VLA policies.
Notably, RT-1~\cite{brohan2022rt} and CogACT~\cite{li2024cogact} have been evaluated for robustness to visual distractors and background variations.
However, their performance under smoke remains limited, suggesting the potential value of behavior-aligned visual restoration in dynamic smoke-obscured environments.

\Cref{fig:qualitative} compares closed-loop manipulation trajectories under different restoration methods.
DiffDehaze~\cite{wang2025learning} recovers much of the background appearance but fails to faithfully restore the target object, resulting in unsuccessful manipulation.
FoundIR~\cite{li2025foundir} exhibits accumulating behavioral deviations during closed-loop execution, eventually pushing the target off the table.
In contrast, SmokeVLA grasps the target despite residual background degradation.
These observations suggest that visual fidelity does not ensure successful manipulation, highlighting the value of preserving task-relevant visual evidence for closed-loop execution.

\vspace{-3mm}
{\flushleft\textbf{Results on VLABench}.}~
Table~\ref{tab:vlabench_smoke} summarizes the SR and PS results on VLABench.
SmokeVLA achieves the best performance in 9 of the 12 reported SR and PS comparisons, with improvements in both metrics over smoke-obscured observations.
These improvements also extend to $\pi_{0.5}$~\cite{intelligence2025pi_}, a policy designed for open-world generalization, further supporting the applicability of SmokeVLA across VLA.

\begin{table}[t]
\caption{
Effect of behavior-aligned restoration framework.
}
\label{tab:framework_ablation}
\vspace{-2mm}
\centering
\scriptsize
\renewcommand{\arraystretch}{1.15}
\setlength{\tabcolsep}{2.5pt}

\begin{tabular*}{\columnwidth}{
@{}l@{\extracolsep{\fill}}ccccc@{}
}
\toprule[1.2pt]
Settings
& Restormer
& \shortstack{\textit{Only Refiner}}
& \shortstack{\textit{w/o PD-ER}}
& \shortstack{\textit{w/o DARL}}
& Ours \\
\midrule[0.8pt]

Surface Placement
& 33.33
& 36.36
& 40.40
& 41.41
& 45.46 \\

Container Placement
& 36.75
& 64.10
& 64.10
& 65.81
& 68.37\\

Avg. $\uparrow$
& 35.04
& 50.23
& 52.25
& 53.61
& 56.92 \\

\bottomrule[1.2pt]
\end{tabular*}
\vspace{-2mm}
\end{table}

\begin{table}[t]
\caption{
Effect of policy-driven evidence restoration.
}
\label{tab:pder_ablation}
\vspace{-2mm}
\centering
\scriptsize
\renewcommand{\arraystretch}{1.15}
\setlength{\tabcolsep}{3pt}

\resizebox{\columnwidth}{!}{%
\begin{tabular}{@{}l|c|ccc|cc|c@{}}
\toprule[1.2pt]

\multirow{2}{*}{Settings}
& \multirow{2}{*}{PRS}
& \multicolumn{3}{c|}{Spatial Guidance}
& \multicolumn{3}{c}{SR (\%)} \\

&
& PRA
& Random
& Pixel Diff.
& Surface
& Container
& Avg. $\uparrow$ \\

\midrule[0.8pt]

\textit{w/o PD-ER}
& -- & -- & -- & --
& 40.40 & 64.10 & 52.25 \\

\textit{w/o PRA}
& \checkmark & -- & -- & --
& 43.43 & 64.10 & 53.77 \\

\textit{w/o PRS}
& -- & \checkmark & -- & --
& 45.45 & 66.67 & 56.06 \\

\textit{PRA $\rightarrow$ Random Map}
& \checkmark & -- & \checkmark & --
& 43.43 & 59.83 & 51.63 \\

\textit{PRA $\rightarrow$ Pixel-Diff. Map}
& \checkmark & -- & -- & \checkmark
& 44.44 & 63.25 & 53.85 \\

Ours
& \checkmark & \checkmark & -- & --
& 45.46
& 68.37
& 56.92 \\

\bottomrule[1.2pt]
\end{tabular}%
}

\vspace{-4mm}
\end{table}

\subsection{Ablation analysis and discussion}
We conduct ablation studies with Octo~\cite{team2024octo} on surface placement and container placement in SimplerEnv~\cite{li2024evaluating}. Success rates are averaged over nine smoke configurations.

\vspace{-3.5mm}
{\flushleft\textbf{Contributions of the main components}.}
Table~\ref{tab:framework_ablation} separates the benefits of the base refiner from those of PD-ER and DARL. Adding the base refiner improves the average SR from $35.04\%$ to $50.23\%$, showing that task-oriented refinement already provides substantial gains over the frozen restoration backbone. Incorporating PD-ER or DARL individually further increases the SR to $53.61\%$ and $52.25\%$, respectively. 
The complete model achieves $56.92\%$, 
outperforming the base refiner by 6.69 percentage points.
The effects are task-dependent: DARL alone improves surface placement but leaves container placement unchanged, whereas combining both components improves both tasks.

\vspace{-2mm}
{\flushleft\textbf{Effect of policy-response conditioning in PD-ER}.}
Table~\ref{tab:pder_ablation} evaluates the global sensitivity score PRS and spatial attribution PRA.
Starting from the variant without PD-ER ($52.25\%$), adding PRS or PRA alone yields average SRs of $53.77\%$ and $56.06\%$, respectively, compared with $56.92\%$ when both are used.
Replacing PRA with random or pixel-difference guidance results in $51.63\%$ and $53.85\%$, respectively. Spatial attribution thus accounts for most of the observed improvement, whereas global sensitivity provides a smaller, task-dependent benefit when paired with PRA.

\vspace{-2mm}
{\flushleft\textbf{Effect of discrepancy-aware supervision in DARL}.}
Within the objective ablation in Table \ref{tab:darl_objectives}, action-consistency and residual-preservation supervision yield an average success rate of $53.61\%$.
Adding GDS regression or SDA ranking individually increases the SR to $55.21\%$ and $55.25\%$, respectively, while combining both achieves $56.92\%$.
These results suggest complementary contributions from global discrepancy estimation and spatial ranking supervision.

\begin{table}[t]
\caption{
Effect of discrepancy-aware representation learning.
}
\label{tab:darl_objectives}
\vspace{-2mm}
\centering
\scriptsize
\renewcommand{\arraystretch}{1.15}
\setlength{\tabcolsep}{3pt}

\begin{tabular*}{\columnwidth}{@{\extracolsep{\fill}}l|ccc|cc|c@{}}
\toprule[1.2pt]

\multirow{2}{*}{Settings}
& \multicolumn{3}{c|}{Components}
& \multicolumn{3}{c}{SR (\%)} \\

& $\mathcal{L}_{\mathrm{act}}+\mathcal{L}_{\mathrm{res}}$
& $\mathrm{Smooth}\mathcal{L}_1$
& $\mathcal{L}_{\mathrm{rank}}$
& Surface
& Container
& Avg. $\uparrow$ \\

\midrule[0.8pt]

\textit{w/o DARL}
& \checkmark & -- & --
& 41.41 & 65.81 & 53.61 \\

\textit{w/o GDS}
& \checkmark & -- & \checkmark
& 40.40 & 70.09 & 55.25 \\

\textit{w/o SDA}
& \checkmark & \checkmark & --
& 45.45 & 64.96 & 55.21 \\

Ours
& \checkmark & \checkmark & \checkmark
& 45.46
& 68.37
& 56.92 \\

\bottomrule[1.2pt]
\end{tabular*}

\vspace{-2.5mm}
\end{table}

\begin{figure}[t]
    \centering
    \begin{subfigure}[t]{0.49\columnwidth}
        \centering
        \includegraphics[width=\linewidth]
        {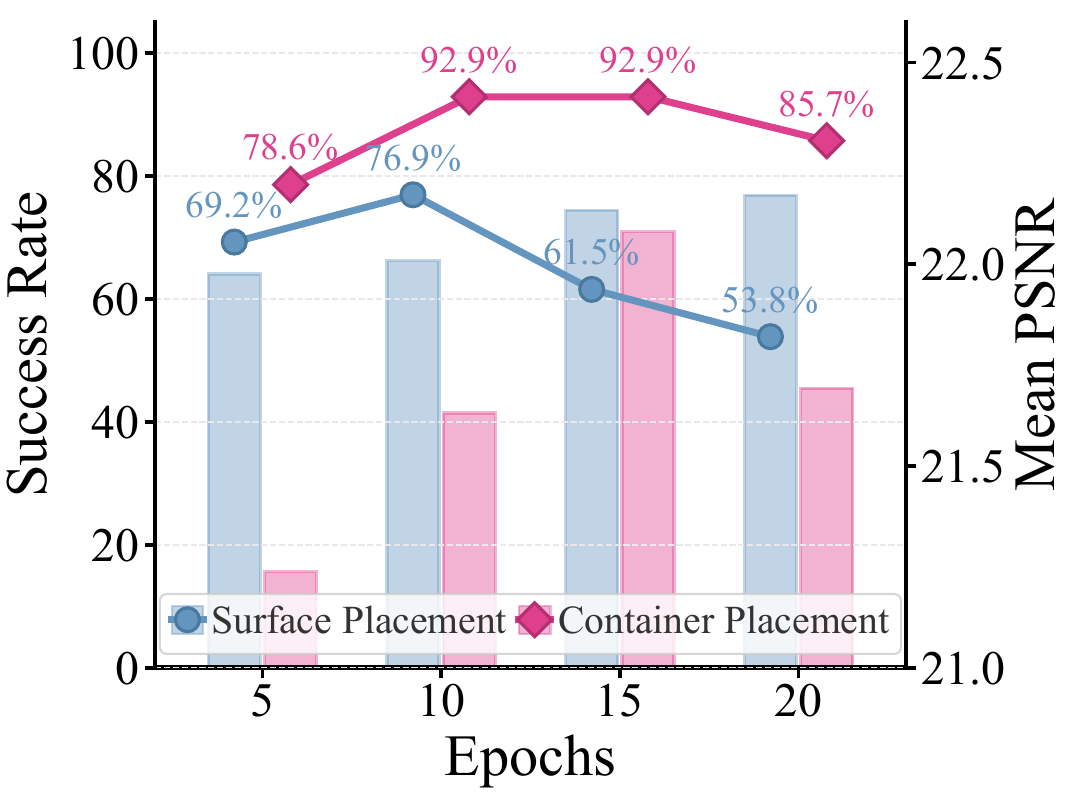}
        \caption{{PSNR-SR relationship}}
        \label{behavior alignment:psnr_sr}
    \end{subfigure}
    \hfill
    \begin{subfigure}[t]{0.49\columnwidth}
        \centering
        \includegraphics[width=\linewidth]
        {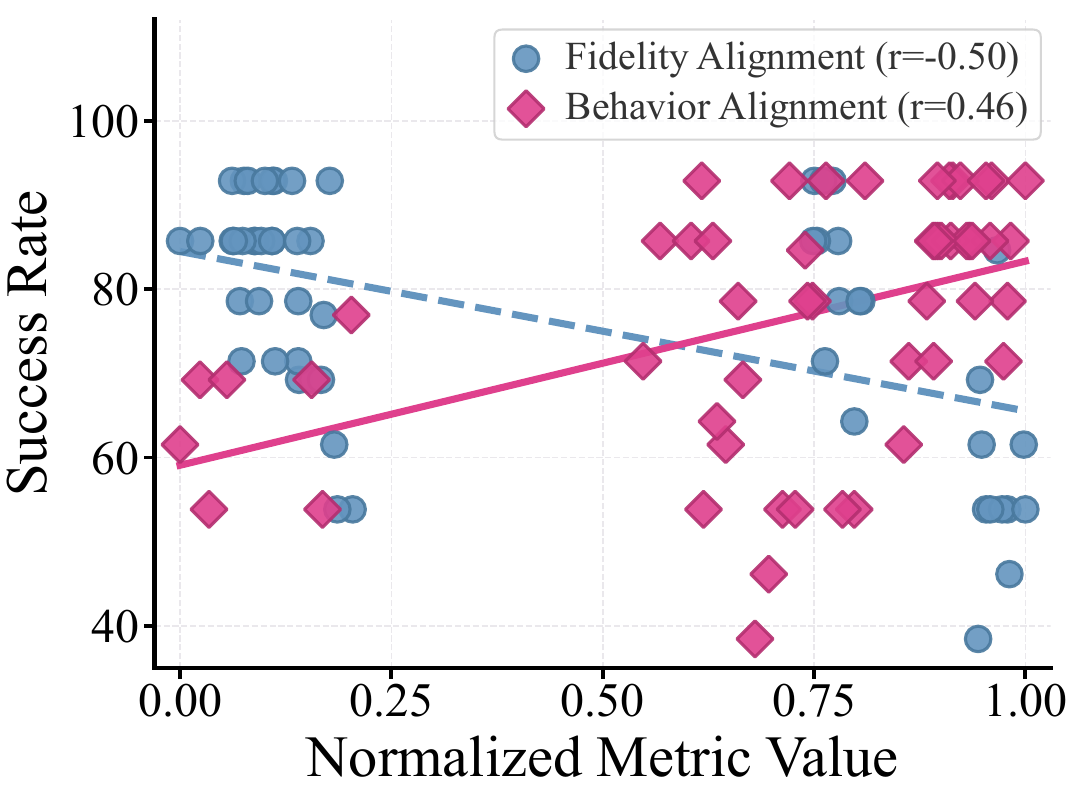}
        \caption{{Correlation comparison}}
        \label{behavior alignment:correlation}
    \end{subfigure}
    \vspace{-3mm}
    \caption{
    Analysis of behavior alignment.
    }
    \label{fig:decision consistency}
    \vspace{-6mm}
\end{figure}

\vspace{-2.5mm}
{\flushleft\textbf{Analysis of behavior alignment}.}
We examine how visual fidelity and decision consistency relate to downstream task success across training checkpoints in a separate extended run.
PSNR and decision consistency are evaluated on a fixed set of state-aligned observations, while SR is measured through closed-loop rollouts on matched tasks under medium-density dark gray smoke. \Cref{fig:decision consistency}\subref{behavior alignment:psnr_sr} shows that changes in PSNR do not consistently track changes in SR, and their relationship differs across tasks.
In \cref{fig:decision consistency}\subref{behavior alignment:correlation}, decision consistency,
measured by the cosine similarity between frozen VLA features
of paired refined and clean observations, is positively
correlated with SR ($r=0.46$), whereas PSNR exhibits a negative
correlation ($r=-0.50$). 
Within this evaluation, higher reconstruction fidelity therefore does not necessarily imply more reliable task execution. These observations support considering policy-related consistency alongside image fidelity when assessing restoration for robotic manipulation.

\begin{figure*}[t]
    \centering

    \begin{subfigure}[b]{0.559\textwidth}
        \centering

        \includegraphics[
            width=0.495\linewidth
        ]{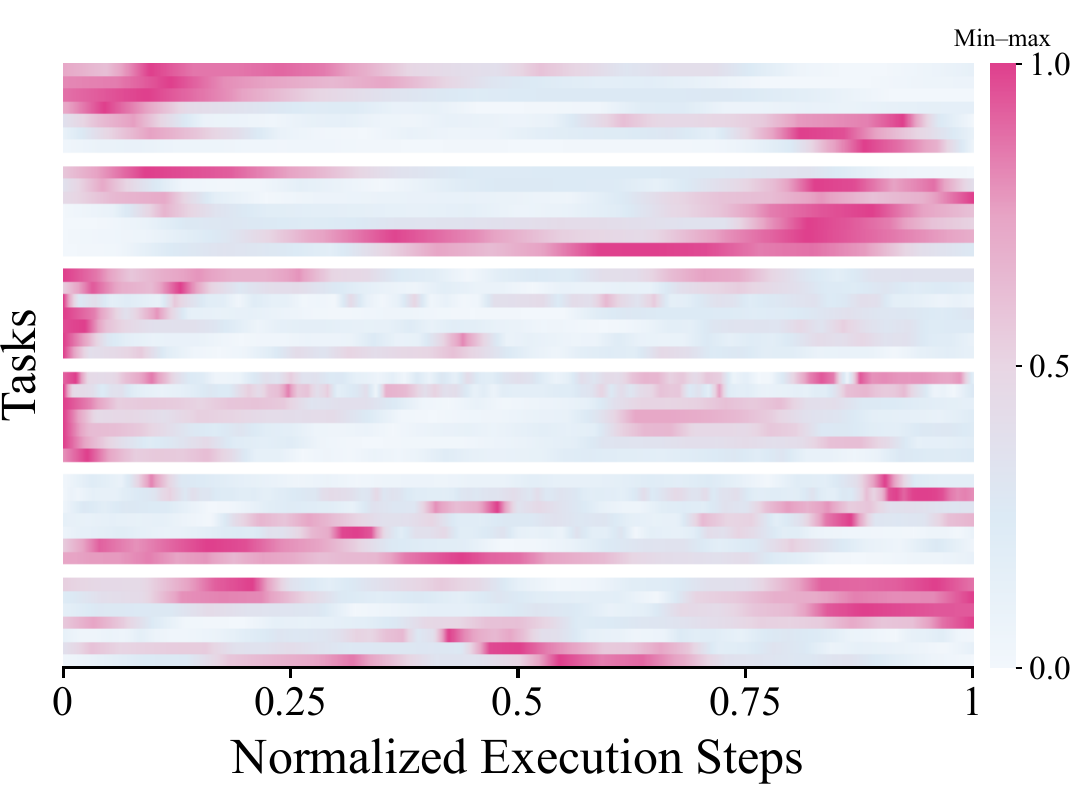}%
        \hspace{0.01\linewidth}%
        \includegraphics[
            width=0.495\linewidth
        ]{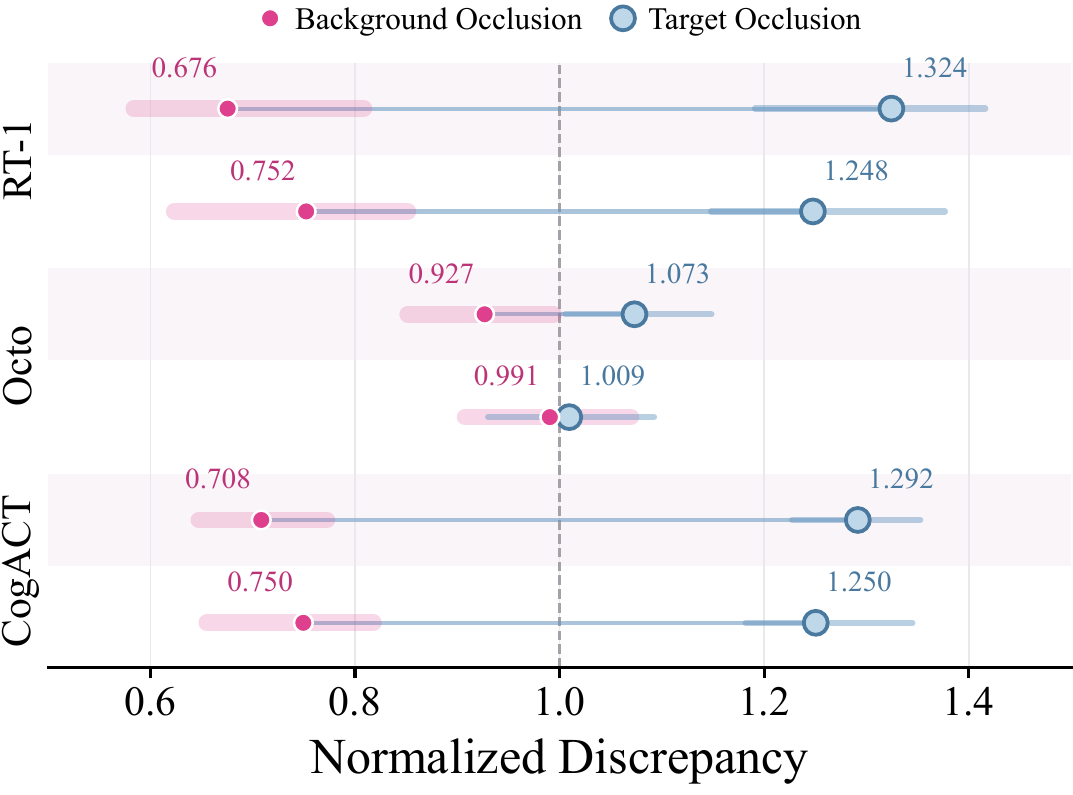}

        \caption{Spatiotemporal representation discrepancies.}
        \label{fig:temporal_spatial_motivation}
    \end{subfigure}%
    \hfill%
    \begin{subfigure}[b]{0.43\textwidth}
        \centering

        \includegraphics[
            width=\linewidth
        ]{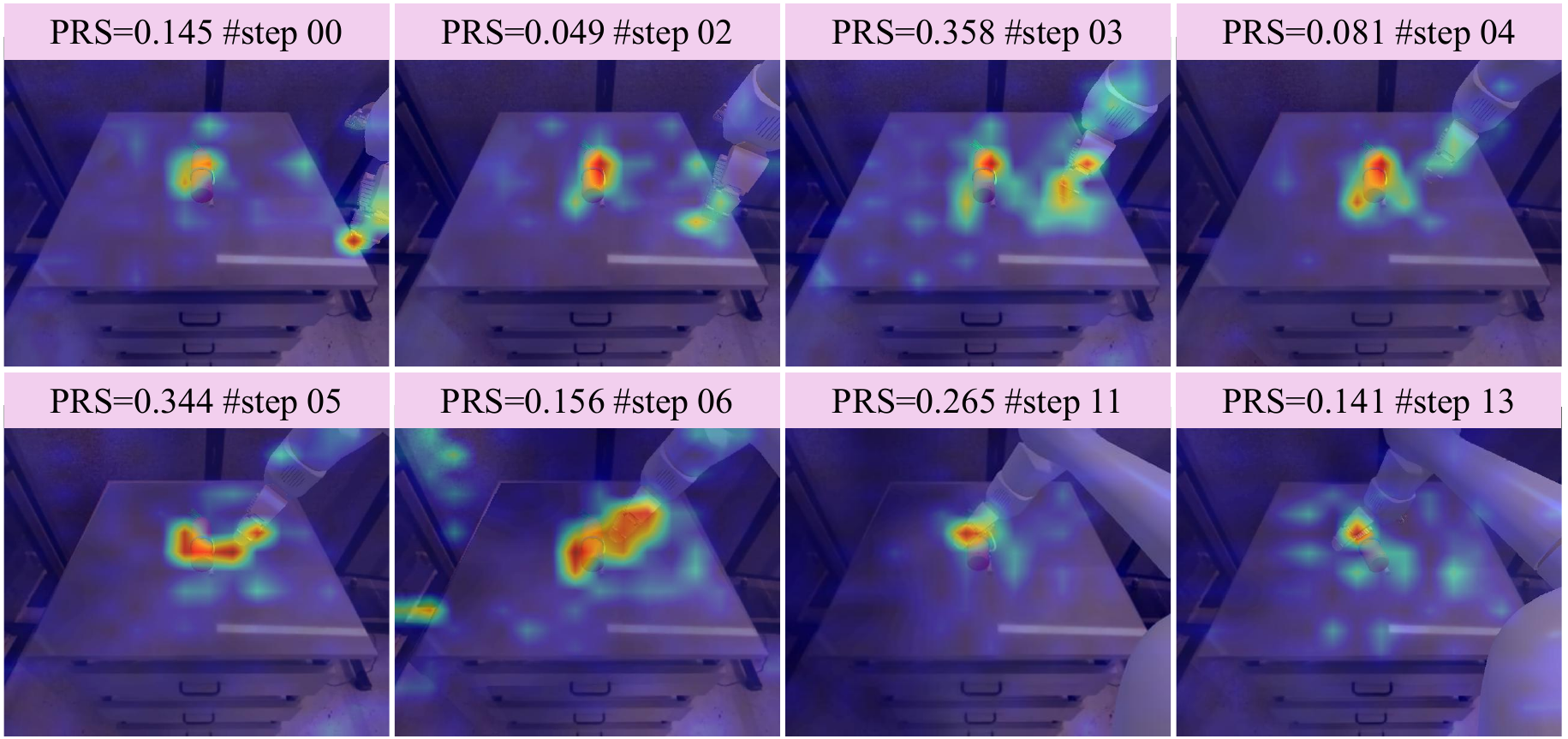}

        \par\vspace{1mm}
        \caption{PRS and PRA across manipulation steps.}
        \label{fig:multi_scenarios}
    \end{subfigure}

    \vspace{-2.5mm}
    \caption{
    Analysis of task-relevant visual evidence.
    (a) Step-wise representation discrepancies across six SimplerEnv tasks and spatial differences between target and background smoke occlusion.
    (b) Visualization of PRS values and PRA maps across manipulation steps.}
    
    \label{fig:task_relevant_evidence}
    \vspace{-5.5mm}
\end{figure*}

\vspace{-2mm}
{\flushleft\textbf{Analysis of task-relevant visual evidence}.}
We analyze how smoke-induced changes in VLA representations vary across execution steps and image regions. Under a fixed smoke pattern, the heatmap in \cref{fig:task_relevant_evidence}\subref{fig:temporal_spatial_motivation} shows that the cosine distance between representations induced by paired clean and smoke-obscured observations varies over time, with high-discrepancy intervals occurring at different stages across tasks. The accompanying spatial comparison shows that smoke perturbations in target-object and background regions produce different representation discrepancies, with the magnitude of this difference depending on the task and policy. These results indicate that the representation response to smoke is not uniform across execution steps or image regions. \Cref{fig:task_relevant_evidence}\subref{fig:multi_scenarios} further visualizes PRS and PRA along a manipulation trajectory.
PRS varies across execution steps, while the attribution maps
change with the current observation and often concentrate near the manipulated object and gripper, illustrating the observation-dependent spatial signals used to condition PD-ER.

\begin{figure}[t]
    \centering
    \begin{subfigure}[t]{0.49\columnwidth}
        \centering
        \includegraphics[width=\linewidth]
        {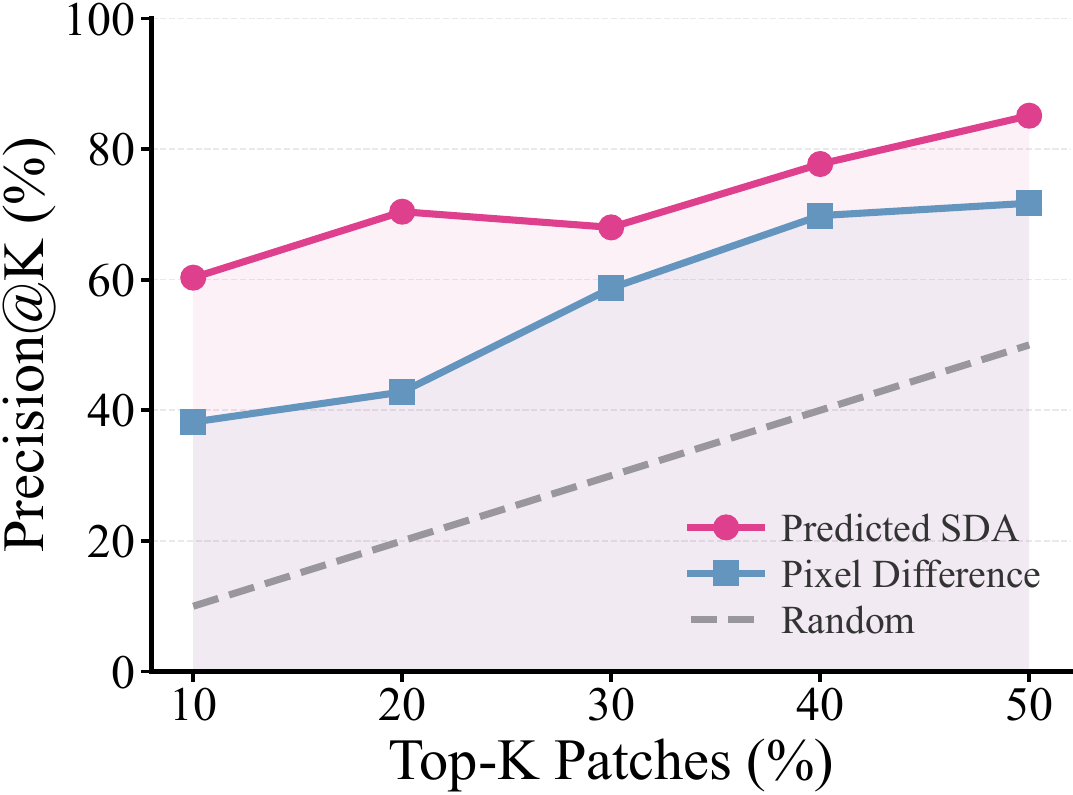}
        \caption{Spatial discrepancy ranking }
        \label{fig: ranking}
    \end{subfigure}
    \hfill
    \begin{subfigure}[t]{0.49\columnwidth}
        \centering
        \includegraphics[width=\linewidth]
        {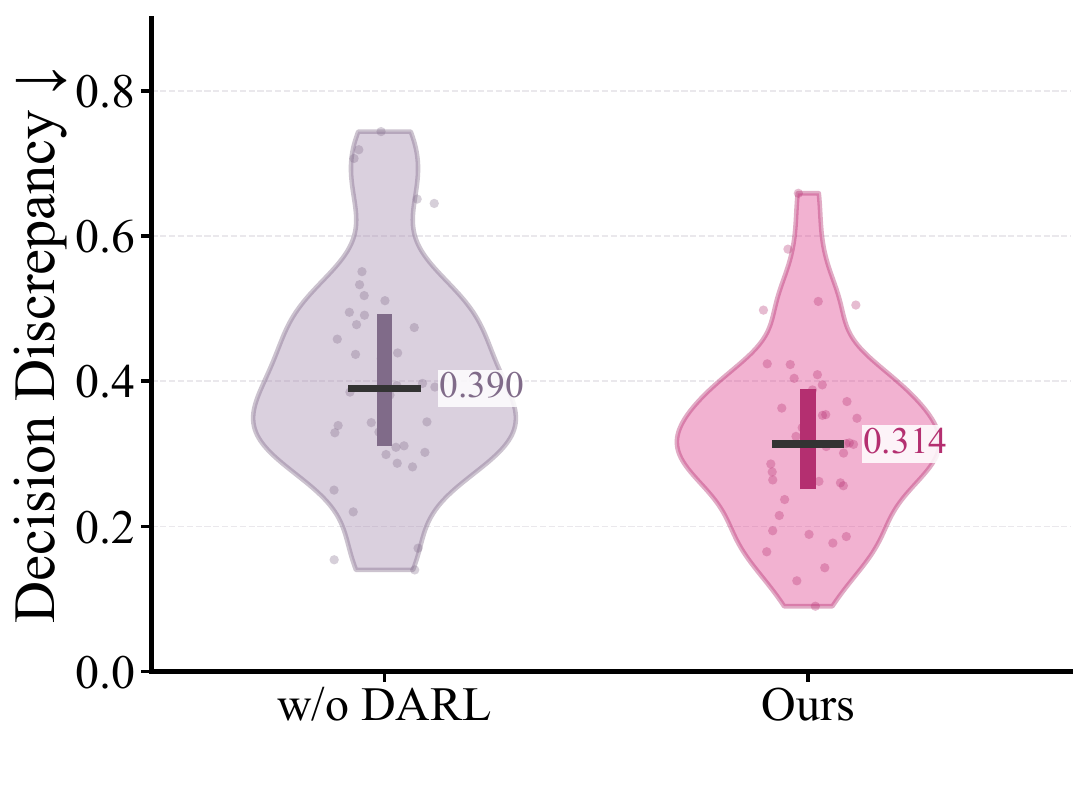}
        \caption{{Decision discrepancy} }
        \label{fig:Decision}
    \end{subfigure}
    \vspace{-2.5mm}
    \caption{
    Analysis of discrepancy-aware representation learning.
    }
    \label{fig:darl_analysis}
    \vspace{-2mm}
\end{figure}

\vspace{-3mm}
{\flushleft\textbf{Analysis of discrepancy-aware representation learning}.}
We evaluate DARL via the agreement between predicted and clean-reference spatial rankings and the representation discrepancies between refined and clean observations.
\Cref{fig:darl_analysis}\subref{fig: ranking} reports Precision@K for predicted SDA rankings against clean-reference SDA. 
The predictor achieves higher precision than pixel-difference and random rankings across the evaluated patch-selection ratios, with larger margins when fewer patches are selected. This indicates better agreement with the clean-reference ranking of patches with high discrepancy attribution.
\Cref{fig:darl_analysis}\subref{fig:Decision} compares the frozen VLA representation
discrepancies between final refined observations and their
clean references, with and without DARL.
The DARL-trained variant exhibits a distribution shifted toward lower discrepancies, with the median decreasing from $0.390$ to $0.314$.
These results are consistent with improved discrepancy prediction and closer clean-reference representation alignment in the evaluated setting.

\begin{table}[t]
\centering
\caption{
Mean inference latency (ms/step).
}
\label{tab:inference_latency}
\vspace{-2mm}
\scriptsize
\renewcommand{\arraystretch}{1.15}
\setlength{\tabcolsep}{2.5pt}

\begin{tabular*}{\columnwidth}{
@{\extracolsep{\fill}}c|cccccc@{}
}
\toprule
Method
& Restormer
& DVD
& FoundIR
& DiffDehaze
& FoundIRv2
& \textbf{Ours} \\
\midrule
Mean latency $\downarrow$
& 234.47
& 131.64
& 350.75
& 3074.54
& 2208.72
& 268.32 \\
\bottomrule
\end{tabular*}
\vspace{-3mm}
\end{table}

\vspace{-1mm}
\subsection{Practical evaluation and limitations}

\noindent\textbf{Inference efficiency.}
\Cref{tab:inference_latency} compares the mean inference latency per control step using RT-1~\cite{brohan2022rt}, measured over 30 steps of the same trajectory. Timing includes restoration and
RT-1 action inference, plus online policy feedback and
refinement for SmokeVLA.
SmokeVLA achieves lower latency than FoundIR~\cite{li2025foundir}, FoundIRv2~\cite{chen2026foundir}, and DiffDehaze~\cite{wang2025learning}, but higher latency than Restormer~\cite{zamir2022restormer} and DVD~\cite{fan2024driving}. Therefore, its task-performance benefits come with additional inference cost relative to these faster restoration methods. This trade-off motivates further runtime optimization for latency-sensitive robotic control.

\begin{figure}[t]
    \centering

    \newsavebox{\RealImageBox}
    \newlength{\RealContentHeight}

    \sbox{\RealImageBox}{%
        \includegraphics[
            width=0.72\columnwidth
        ]{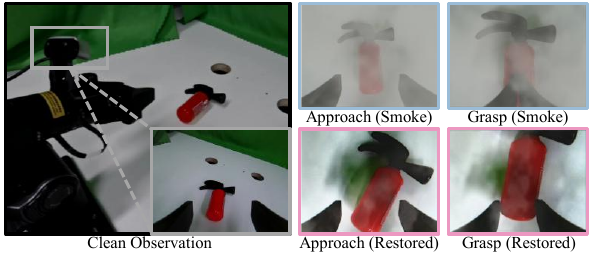}%
    }

    \setlength{\RealContentHeight}{%
        \dimexpr
        \ht\RealImageBox+\dp\RealImageBox
        \relax
    }

    \begin{minipage}[t]{0.72\columnwidth}
        \centering
        \vspace{0pt}

        \parbox[c][\RealContentHeight][c]{\linewidth}{%
            \centering
            \usebox{\RealImageBox}%
        }

        \par\vspace{1mm}
        {\scriptsize (a) Real-world examples}
    \end{minipage}%
    \hfill%
    \begin{minipage}[t]{0.26\columnwidth}
        \centering
        \vspace{0pt}

        \parbox[c][\RealContentHeight][c]{\linewidth}{%
            \centering
            \includegraphics[
                width=\linewidth,
                height=\RealContentHeight,
                keepaspectratio
            ]{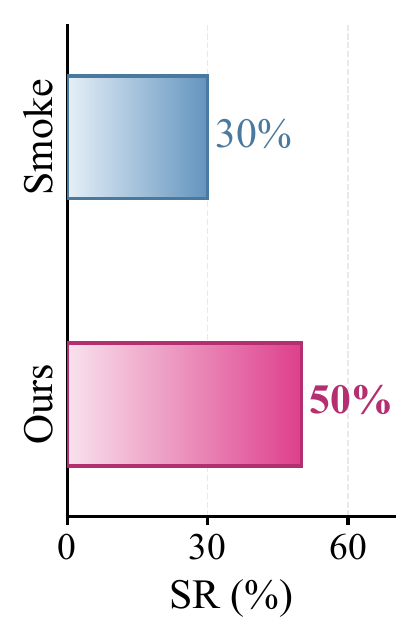}%
        }

        \par\vspace{1mm}
        {\scriptsize (b) Success rate}
    \end{minipage}

    \vspace{-2mm}
    \caption{
    Real-robot evaluation of SmokeVLA.
    }
    \label{fig:real_robot}
    \vspace{-5mm}
\end{figure}

\noindent\textbf{Real-robot evaluation.}
We conduct preliminary grasping experiments on an AgileX PiPER 6-DoF robotic arm, with ten trials per setting. As shown in \cref{fig:real_robot}, SmokeVLA achieves a success rate of $50\%$, compared with $30\%$ when the policy directly uses smoke-obscured observations. These results suggest potential benefits beyond simulation, but the small number of trials and remaining failures limit conclusions about real-world reliability. Broader evaluation across manipulation tasks, smoke conditions, and restoration baselines is needed to assess the robustness of the gains.

\section{Conclusion}
\vspace{-1mm}
We have presented SmokeVLA, a behavior-aligned embodied visual restoration framework for VLA manipulation in smoke-obscured environments.
Specifically, we first formulate policy-driven evidence restoration to guide visual refinement through observation-dependent policy feedback, and discrepancy-aware representation learning to supervise the shared refinement features using clean-reference discrepancies.
Furthermore, we construct SmokeVLABench with 80K paired clean/smoke observations for clean-reference supervision and closed-loop evaluation.
Extensive experiments across six frozen VLA policies and 12 simulated manipulation tasks demonstrate improved task success over a range of existing visual restoration methods.
%



{
    \small
    \bibliographystyle{ieeenat_fullname}
    \bibliography{main}
}


\end{document}